%% file: cocoa_aamas_prev.tex
\documentclass[sigconf]{aamas}

\usepackage{balance}
\usepackage{tabularx}
\usepackage{tikz}
\usepackage{sansmath}
\usetikzlibrary{arrows.meta,backgrounds,calc,fit,positioning}

\makeatletter
\gdef\@copyrightpermission{
  \begin{minipage}{0.2\columnwidth}
   \href{https://creativecommons.org/licenses/by/4.0/}{\includegraphics[width=0.90\textwidth]{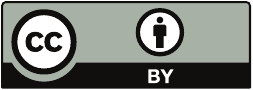}}
  \end{minipage}\hfill
  \begin{minipage}{0.8\columnwidth}
   \href{https://creativecommons.org/licenses/by/4.0/}{This work is licensed under a Creative Commons Attribution International 4.0 License.}
  \end{minipage}
  \vspace{5pt}
}
\makeatother

\setcopyright{ifaamas}
\acmConference[AAMAS 2027]{Proc.\@ of the 26th International Conference
on Autonomous Agents and Multiagent Systems (AAMAS 2027)}{3--7 May 2027}{Hanoi, Vietnam}{M.~Baldoni, F.~Fang, W.~Yeoh, N.~Yorke-Smith (eds.)}
\copyrightyear{2027}
\acmYear{2027}
\acmDOI{}
\acmISBN{}

\acmSubmissionID{1756}

\submissionType{Research Paper Track}

\title{Grounding Partner Intent in Physical Outcomes for Cooperative Robot Support}

\author{Josse Van de Kerckhove}
\affiliation{
  \department{IDLab, Department of Information Technology}
  \institution{Ghent University - imec}
  \city{Ghent}
  \country{Belgium}}
\email{josse.vandekerckhove@ugent.be}

\author{Victor Tuytte}
\affiliation{
  \department{IDLab, Department of Information Technology}
  \institution{Ghent University - imec}
  \city{Ghent}
  \country{Belgium}}

\author{Pieter Van Molle}
\affiliation{
  \department{IDLab, Department of Information Technology}
  \institution{Ghent University - imec}
  \city{Ghent}
  \country{Belgium}}

\author{Bart Dhoedt}
\affiliation{
  \department{IDLab, Department of Information Technology}
  \institution{Ghent University - imec}
  \city{Ghent}
  \country{Belgium}}

\author{Pieter Simoens}
\affiliation{
  \department{IDLab, Department of Information Technology}
  \institution{Ghent University - imec}
  \city{Ghent}
  \country{Belgium}}

\begin{abstract}
When two robots that were not designed or trained together must work on the same object, they need a simple way to coordinate.
We study an asymmetric form of this zero-shot cooperation, in which the two robots are never trained jointly.
An acting robot arm announces in natural language what it will do to an object, and a support arm must decide where to grip or hold the object, and from which direction, so that the action succeeds.
The message, and not the object's position and orientation, determines the right choice: different support actions can be applied to a given geometry depending on the partner's stated intent, for example when a leg is screwed in or unscrewed.
We present CoCoA (Communicating Cooperative Affordances), a policy for the support robot.
For each candidate support action, CoCoA predicts how the object will move and scores that motion against the stated intent.
After a failed attempt, it also uses the motion it observed.
On 14 simulated tasks with four pieces of furniture, CoCoA reaches the highest overall support success: 60.0\%, against 40.7\% for the strongest baseline.
Changing only the message changes the support action that CoCoA selects.
In a qualitative demonstration, a real UR3 arm executed CoCoA's support action.
\end{abstract}

\keywords{ad hoc teamwork, agent communication, physical cooperation, language grounding, heterogeneous robots}

\begin{document}

\begin{teaserfigure}
  \centering
  \includegraphics[width=\textwidth]{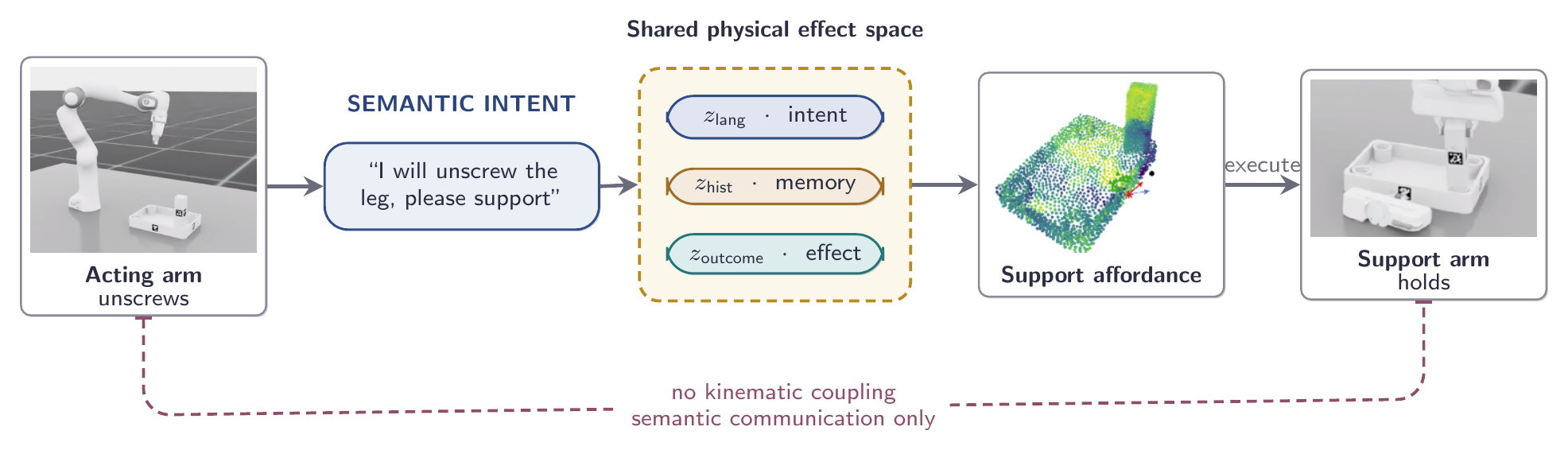}
  \caption{\textbf{Support through a language channel.} The acting arm states its goal in a message (shortened here), the only link between the two arms. CoCoA relates the stated intent ($z_l$), the context of earlier attempts ($z_H$), and the predicted object motion for each candidate action ($z_{o,j}$), and selects where and from which direction the support arm holds the object.}
  \Description{Pipeline overview: an acting arm in simulation sends the message "I will unscrew the leg, please support". The message, retry memory, and predicted outcome are embedded in a shared physical-effect space, and a support-affordance heatmap on the point cloud selects where the support arm holds the object. A dashed line notes there is no kinematic coupling between the arms, only semantic communication.}
  \label{fig:teaser}
\end{teaserfigure}

\maketitle

\section{Introduction}

Ad hoc teamwork asks an agent to cooperate with teammates it was not designed or trained with~\cite{Stone2010AdHoc,Mirsky2022AdHocSurvey}, often by inferring models of those teammates from their observed behavior~\cite{Barrett2017MakingFriends,Albrecht2018Modelling}. Physical cooperation between heterogeneous robot arms complicates this approach: differences in morphology and control can make another robot's actions difficult to interpret directly, and in contact-rich tasks the moment that matters---holding, bracing, or stabilizing an object while the partner changes its state---leaves little time to infer intent from motion alone. We consider two robot arms: an acting arm that manipulates an object, and a support arm that holds the object so that the manipulation succeeds. The decision of the support arm is its \emph{support action}: the contact point where its gripper touches the object, and the approach direction along which the gripper moves onto that point. On most tasks the support arm braces the object in place. When the object is lifted, the support arm grips a second edge and lifts together with the acting arm. Which support action helps depends not only on the object's geometry but on what the partner is about to do to it.

The usual alternative to modelling a partner is to let the agents communicate~\cite{Zhu2024CommSurvey,Foerster2016Communicate}. We take this route: the acting robot states what it is about to do before it acts. It states this in natural language, for two reasons. First, natural language avoids a problem of technical interoperability. A structured or symbolic protocol works only if both robots implement the same specification: the same message format, coordinate conventions, and action vocabulary. Natural language reduces the need for a predefined, task-specific communication protocol, which makes it a promising interface for cooperation between robots with different embodiments and control systems. Second, recent agentic AI systems show that language is rich enough to coordinate complex tasks, including tasks shared by several robots~\cite{Wang2024LLMAgents,Mandi2024RoCo,Ahn2022SayCan}.

This paper asks what a support arm should do with such a statement. Consider an upside-down desk whose geometry and pose are fixed. An acting robot may say either ``I will tighten the leg'' or ``I will loosen the leg.'' The visible scene is unchanged, yet the anticipated rotation reverses, and the useful support action may change with it. Similar ambiguity appears between pulling and pushing a drawer, or attaching and detaching a cabinet door. Geometry can identify possible points for gripping or holding, but it cannot determine which physical transformation another agent intends to produce. Cooperative support therefore requires a representation of partner intent that is grounded in the consequences of contact. Terms such as \emph{pull}, \emph{lift}, and \emph{attach} imply different directional motions and failure modes, and semantic similarity alone does not reveal whether a candidate support action will resist, permit, or interfere with the intended transformation.

Existing approaches do not cover this setting. Learned communication protocols presume that the agents were trained together~\cite{Foerster2016Communicate,Lazaridou2020Emergent}, collaborative affordance methods choose support from geometry and interaction feedback alone~\cite{DualAfford2022,BiAssemble2025,A3D2026}, and vision-language-action (VLA) models treat language as an instruction for the robot that receives it~\cite{RT22023,pi0,pi05}. We study a different communication contract: a human-readable message describes a partner's future action, and the support arm must infer a physically complementary response.

This paper makes three contributions. First, we formulate language-mediated physical support between heterogeneous agents as a support-selection problem conditioned on a partner message, segmented 3D geometry, and the outcomes of earlier attempts. Second, we introduce CoCoA, a policy for the support arm that grounds the partner's message in candidate-level predictions of object motion, building on adaptive collaborative affordances. Third, we define a controlled four-object, 14-task benchmark and paired language interventions that test whether changing only the communicated intent produces the corresponding change in support behavior. Figure~\ref{fig:teaser} illustrates this communication setting.

\section{Related Work}

\subsection{Ad Hoc Teamwork and Agent Communication}

Ad hoc teamwork studies agents that must cooperate with unfamiliar teammates without pre-coordination~\cite{Stone2010AdHoc,Mirsky2022AdHocSurvey}. Many approaches infer models of teammates from their behavior~\cite{Barrett2017MakingFriends,Albrecht2018Modelling}, and zero-shot coordination studies agents that must coordinate with partners unseen during training~\cite{Hu2020OtherPlay}. Teamwork theory emphasizes shared plans, mutual beliefs, and commitments about the joint activity~\cite{Grosz1996SharedPlans}. In emergent communication, agents often develop task-specific protocols through joint training~\cite{Foerster2016Communicate,Lazaridou2020Emergent}, and robots have used natural language to request physical help from people~\cite{Tellex2014AskingHelp}. CoCoA sits between these lines: the channel is natural language rather than a learned protocol, the partner's intent is announced rather than inferred from its motion, and the support arm never observes or shares the partner's action space. Its task is to ground the announcement in the physical consequences of its own candidate actions.

\subsection{Language-Conditioned Manipulation}

Grounding language in robot actions is well studied. Many methods map a language instruction to the actions of the receiving robot, for example through separate semantic and spatial pathways~\cite{CLIPort2022}, action prediction in a voxel grid~\cite{PerAct2023}, or vision-language-action (VLA) models built on web-scale vision-language pretraining~\cite{CLIP2021,RT22023,pi0,pi05}. Others localize the affordance an instruction refers to in a 3D point cloud~\cite{OpenAD2023,Nguyen3DAPNet2024}, together with its motion type and axis~\cite{AffordBot2025}. In most of these approaches, the instruction mainly specifies what the receiving robot itself should do. Recent collaborative VLAs begin to use a collaborator's cues or to split a joint instruction across agents~\cite{RoboticAssistant2025,MAVLA2026}. In our setting, the message instead describes what another robot will do, and the support arm must infer a complementary support action. CoCoA outputs this action as a contact point and an approach direction rather than a full-arm action sequence, which allows a direct comparison with the collaborative-affordance methods below.

\subsection{Collaborative Affordances}

Once the support arm knows what its partner will do, it must still decide where to hold the object. Affordance learning addresses this object-robot side of the problem: it predicts, for each point of an object, whether a gripper can usefully interact there~\cite{Where2Act2021}. Collaborative affordances extend this to two grippers by predicting where the second gripper should act given the first, for dual-gripper manipulation~\cite{DualAfford2022} and bimanual assembly~\cite{BiAssemble2025}. A3D adds adaptation: after a failed support attempt, it uses the observed object motion to propose a better support~\cite{A3D2026}. CoCoA inherits this affordance, proposal, and critic organization and the use of earlier attempts. These methods, however, choose the support from geometry and observed motion alone, so they cannot distinguish two tasks that differ only in the partner's intent. CoCoA adds the partner's message and a candidate evaluator that relates the stated intent to the predicted object motion.

\subsection{Predicting and Observing Physical Effects}

CoCoA judges a candidate support action by its physical effect: will the object stay in place, or slide, rotate, or tip, while the partner acts? This requires knowing how an object reacts to contact, which can be predicted or observed. Interaction networks learn to predict object dynamics from simulated trajectories or video~\cite{Battaglia2016InteractionNetworks,Watters2017VIN}. Interactive perception instead acts on an object and uses the resulting state changes to reveal properties that passive observation cannot~\cite{Bohg2017InteractivePerception}, and A3D uses such observed effects to adapt assembly support~\cite{A3D2026}. CoCoA combines both. Before acting, it predicts the object motion each candidate would cause and compares it with the transformation stated in the message. After a failed attempt, it adds the executed action and the measured object motion to a retry context, and the partner's intent selects which earlier effects are relevant for the next choice.

\section{Problem Formulation}
\label{sec:problem}

We call the problem a \emph{collaborative contact task}: two robot arms act on the same object, one arm performs the intended transformation, and whether that transformation succeeds depends on where and how the other arm contacts the object. In our tasks, the object consists of two rigid parts. The acting arm grips one part and transforms it: it turns a threaded leg, pulls out a leg, slides a drawer or a door, or lifts the whole object. The support arm places its gripper on the other part. On most tasks it braces that part in place. When the object is lifted, the support arm grips a second edge and lifts together with the acting arm.

The problem resembles instruction-to-action mapping, with one difference: the message describes the partner's action, not the support action, so the support arm must infer an action that complements it. This is hard because the same object in the same pose can require different support for opposite intents, such as screwing a leg in or unscrewing it, pulling or pushing a drawer, or attaching or detaching a door, and because a support action can only be judged by its physical effect on the object.

We judge the support rather than the acting arm. On non-lift tasks, an attempt succeeds if the support part stays in place while the acting arm moves and the object does not tip over. On lift tasks, the object must rise while staying level and in place.

Formally, the acting arm sends a natural-language message $l$ describing its intended transformation. The support robot observes a segmented object point cloud
$P=\{x_n\}_{n=1}^{N}$, where $x_n$ contains a 3D point and available local features. If an attempt fails, the support arm can try again. The executed action and the measured motion of the support part are then added to a retry context. A failed attempt reveals what the point cloud does not show: how the object reacts to force, for example in which direction the desktop slipped. The support robot may therefore also receive the retry context
\begin{equation}
H=\{(a_i,m_i)\}_{i=1}^{h}, \qquad h\leq h_{\max},
\label{eq:history}
\end{equation}
where $a_i=(p_i,u_i)$ is an executed support action and $m_i$ is the resulting relative pose change of the support part, represented as a rigid transform. The set in~\eqref{eq:history} is empty on the first attempt.

The policy outputs
\begin{equation}
a^*=(p^*,u^*), \qquad p^*\in P, \quad u^*\in\mathbb{R}^3, \quad \lVert u^*\rVert_2=1,
\label{eq:action}
\end{equation}
where $p^*$ is a contact point and $u^*$ is a normalized approach direction. Not every action can be executed: the approach direction must stay close to the outward surface normal, lift tasks require a vertical approach, and on lift tasks the contact must lie away from the acting arm's grasp. These constraints define the feasible set $\mathcal{F}(P)$, the same for all methods. The support robot should select the feasible action that maximizes the probability of success,
\begin{equation}
a^*=\arg\max_{a\in\mathcal{F}(P)}\Pr(\text{success}\mid a,l,P,H),
\label{eq:goal}
\end{equation}
which CoCoA approximates with the ranking in~\eqref{eq:selection}. The policy thus only decides where the gripper touches the object and from which direction it approaches. Moving the gripper there is left to the robot's motion controller.

\section{Method}

\subsection{Overview and A3D Foundation}

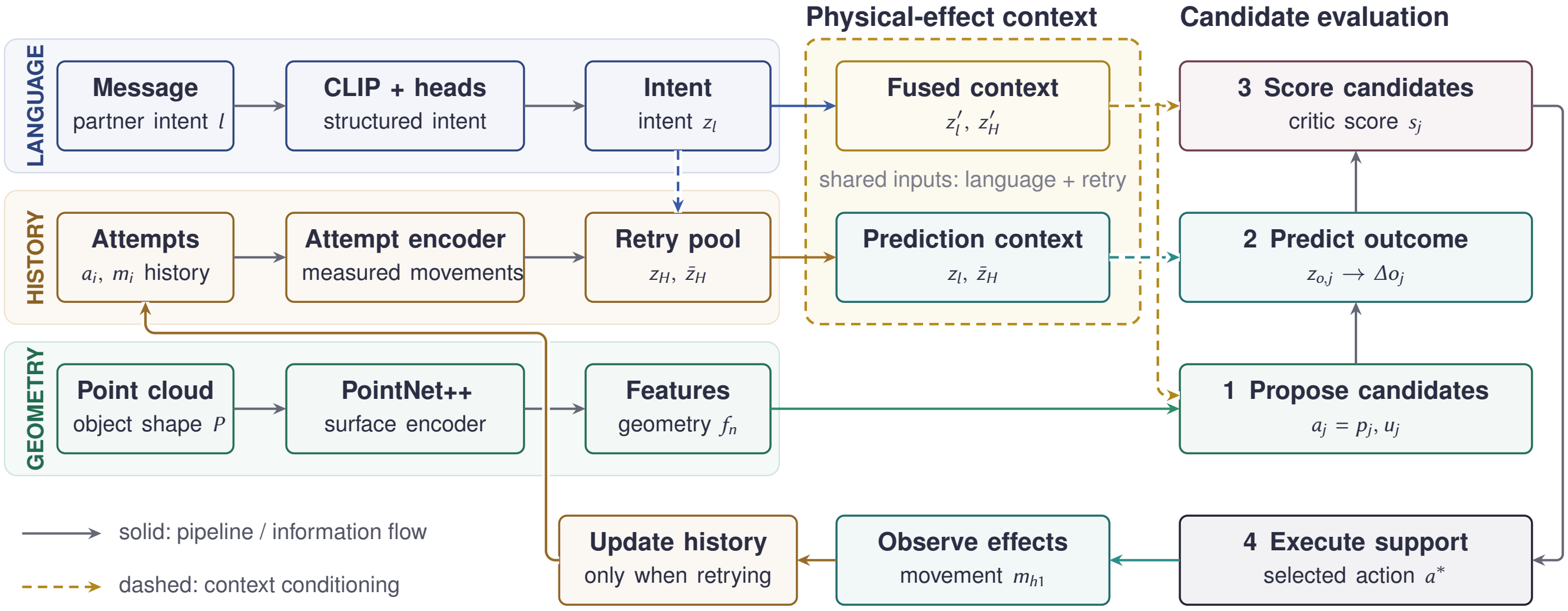
\begin{figure*}[t]
  \centering
  \input{fig_architecture}
  \caption{\textbf{CoCoA architecture and support pipeline.} The fused streams $(z_l',z_H')$ condition candidate proposal and scoring. For each candidate $a_j=(p_j,u_j)$, the outcome model predicts a latent effect $z_{o,j}$ from the original intent $z_l$ and the mean observed effect $\bar z_H$, and the critic uses $z_{o,j}$ to compute the score $s_j$. The decoder from $z_{o,j}$ to ${\Delta o}_j$ is used only during training. Feasibility, affordance $A(p_j)$, and the direction prior $\pi(a_j)$ combine with $s_j$ to select $a^*$. Solid arrows show information flow, and dashed arrows show conditioning.}
  \label{fig:architecture}
  \Description{Block diagram of the CoCoA pipeline. Three input lanes (language, retry history, point-cloud geometry) feed a physical-effect context and a candidate-evaluation column that proposes candidates, predicts their outcomes, scores them, and executes the selected support action. Observed effects update the retry history.}
\end{figure*}

CoCoA maps a partner message to a support action through five steps. It encodes the message as partner intent, pools retry effects relevant to that intent, proposes feasible candidate contacts and directions from object geometry, predicts each candidate's object motion, and ranks candidates by how well that motion fits the intent. The point-cloud affordance, proposal, critic, and interaction-feedback structure follows A3D~\cite{A3D2026}. The intent representation and candidate-level outcome comparison are CoCoA's principal additions. Figure~\ref{fig:architecture} shows this pipeline.

\subsection{Partner-Intent Representation}
\label{sec:intent}

A frozen CLIP encoder~\cite{CLIP2021} maps the partner message to a semantic embedding. Auxiliary heads, learned in a supervised manner, predict operation family, motion type, signed motion axis, and likely unsupported-object failure. These predictions distinguish actions such as push, pull, rotate, lift, insert, and screw. They also distinguish translational, rotational, and lift motion, as well as coarse outcomes such as sliding, rotation, tipping, unintended lift, or stability. Their embeddings are fused with the sentence representation to form intent feature $z_l$, imposing physical structure while retaining the original language information.

When retry context is available, the latest observed movement is assigned to one of five coarse categories: lateral slide, rotation, tip, unintended lift, or stable. A gated category embedding refines the intent used for proposal and ranking. The outcome predictor keeps the original $z_l$, so its prediction stays tied to the communicated transformation.

\subsection{Geometry and Previous-Attempt Context}

A PointNet++ encoder~\cite{PointNetPP2017} maps $P$, with 2,048 points per rigid part, to per-point features $f_n$. Not every point is equally relevant to a given intent: a rotation depends on surfaces near the threaded axis, while a lift depends on surfaces that can bear vertical load. Pointwise spatial gating therefore uses the fused intent $z_l'$ (defined below) to emphasize geometry relevant to the current transformation without replacing the geometric features. Point clouds are centered and isotropically scaled but not rotated, so absolute orientation is preserved.

Retry context follows the same idea: an earlier attempt is informative only to the extent that it is relevant to what the acting robot currently intends. CoCoA keeps at most eight previous attempts, each encoded as a geometry-aware token and a separate action-effect token. Partner intent attends over the action-effect tokens, which serve as keys, and pools the geometry-aware tokens, which serve as values, into $z_H$. The attention weights thus depend on the executed action and its observed effect rather than on the shape around the contact. The unweighted mean of the action-effect tokens gives $\bar z_H$, a candidate-independent summary used for outcome prediction. An empty history, as on the first attempt, maps to masked zero features. The tokens carry no positional encoding, so the corrective module of Section~\ref{sec:intent} identifies the latest movement separately. Bidirectional fusion then lets intent and history refine each other, producing the fused streams $z_l'$ and $z_H'$ used for candidate proposal and scoring.

\subsection{Support Proposal}

The affordance head selects 16 high-value contact points. At each point, a conditional variational generator proposes a nominal approach direction from geometry, intent, and retry context. This direction is replaced by the closest direction the robot is allowed to use, and 15 further allowed directions are added, giving 16 directions per point and 256 candidates in total.

\subsection{Candidate Outcome and Goal Compatibility}

For every candidate, an outcome model predicts a latent physical effect and decodes it to a 6-D displacement $\Delta o_j$ of the support part over the attempt, containing translation and axis--angle rotation measured in the simulator, with translation normalized by object radius and rotation by $\pi$:
\begin{align}
z_{o,j} &= F_o(f(p_j),u_j,z_l,\bar z_H), \\
{\Delta o}_j &= D_o(z_{o,j}).
\label{eq:outcome}
\end{align}
Here $F_o$ is the outcome model and $D_o$ a decoder. At inference, the critic directly uses the predicted latent effect $z_{o,j}$. The decoder is used only during training, where it supervises this latent representation with the observed object motion.
The critic combines the candidate, local geometry, fused intent, retry context, and predicted effect $z_{o,j}$. It is trained jointly with a comparator that projects the intent and $z_{o,j}$ into a common space and compares them. The comparator's output is added to the critic's logit before the sigmoid, so it is part of the score $s_j$ rather than a separate score. The message is thus judged by its predicted physical consequence, not by sentence similarity alone.

\subsection{Ranking}
\label{sec:selection}

CoCoA ranks the feasible candidates by contact affordance, critic score, and similarity to the learned nominal direction:
\begin{equation}
j^*=\arg\max_{j:\,a_j\in\mathcal{F}(P)} s_j\,A(p_j)\,\pi(a_j),
\label{eq:selection}
\end{equation}
Here $A(p_j)$ is pointwise affordance and $\pi(a_j)$ favors directions close to the learned nominal proposal. All three factors lie in $[0,1]$: $s_j$ and $A(p_j)$ are sigmoid outputs, and $\pi(a_j)$ is the cosine to the nominal direction, clipped at zero.

\subsection{Training Objectives}

Training proceeds in three stages that follow the blocks of Figure~\ref{fig:architecture}. Phase~1 trains the context blocks (the heads in \emph{CLIP + heads} with CLIP frozen, the \emph{Attempt encoder} and \emph{Retry pool}, \emph{PointNet++}, and the fused and prediction contexts) together with \emph{Predict outcome} and \emph{Score candidates}. Its objective combines score and motion regression with classification, cross-modal alignment, and counterfactual message-outcome supervision. Phase~2 freezes these blocks and trains the direction generator in \emph{Propose candidates}, and Phase~3 trains the affordance head of the same block on successful support contacts. This staging avoids treating the critic, which is supervised only on executed actions, as an oracle for unseen contacts. The phases run for 400, 200, and 200 epochs. Early in Phase~1, the retry context grows from zero to eight attempts, and the critic sees measured outcomes before switching to predicted ones.

\section{Experiments}
\label{sec:results}

After the benchmark, baselines, and metrics, each experiment answers one question: does grounding partner intent improve support (Section~\ref{sec:exp-main}), does the message causally change the selected support action (\ref{sec:causal}), how does CoCoA use earlier attempts (\ref{sec:retry-context}), how much do the results depend on the text encoder (\ref{sec:exp-language}), and how does CoCoA compare with a fine-tuned VLA (\ref{sec:exp-vla})? A hardware demonstration closes the section (\ref{sec:hardware}).

\subsection{Controlled Multi-Object Benchmark}
\label{sec:benchmark}

\begin{figure*}[t]
  \centering
  \includegraphics[width=\textwidth]{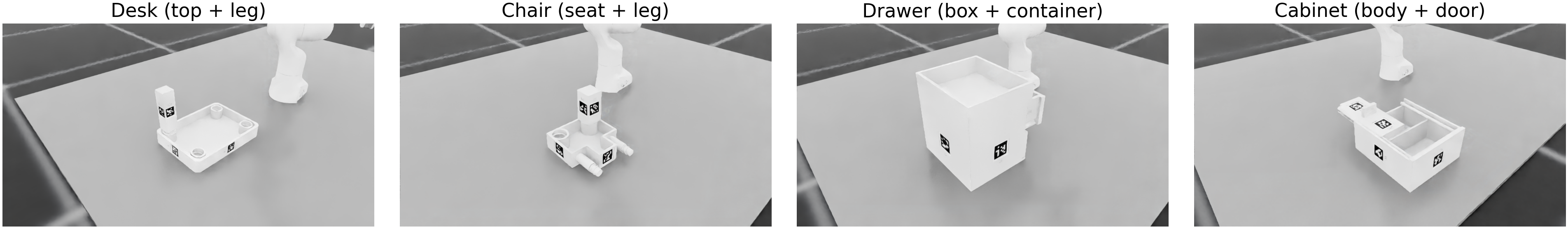}
  \caption{The four simulated object families, adapted from FurnitureBench~\cite{FurnitureBench2023}. Each scene contains the manipulated part and the part on which the support action is applied.}
  \label{fig:benchmark-objects}
  \Description{Four simulated scenes side by side: a desk with a leg, a chair with a leg, a drawer box in its container, and a cabinet with its door, each next to a robot arm.}
\end{figure*}

We evaluate 14 support tasks across four object families (Table~\ref{tab:benchmark}), shown in Figure~\ref{fig:benchmark-objects}. The tasks repeat four operations (rotate, translate, attach or detach, and lift) on different objects and, where physically meaningful, pair a task with its opposite transformation, so that the intended object motion reverses while the visible scene stays the same. Each task has five message templates that differ in wording and level of detail (Table~\ref{tab:messages}).

\begin{table}[t]
\caption{Controlled benchmark composition. \texttt{[opp.]} marks the physical reverse of the row above (same object and geometry, opposite motion).}
\label{tab:benchmark}
\centering
\scriptsize
\setlength{\tabcolsep}{2.6pt}
\renewcommand{\arraystretch}{0.9}
\begin{tabularx}{\columnwidth}{@{}llX@{}}
\toprule
Object & Task & Acting robot's transformation \\
\midrule
Desk & Desk screw & tighten (screw in, CW) the leg \\
Desk & Desk unscrew & loosen (CCW) the leg [opp.] \\
Desk & Desk pull & pull the leg from its socket \\
Desk & Desk lift & lift the desk by its top \\
\midrule
Chair & Chair screw & tighten (screw in, CW) a leg \\
Chair & Chair unscrew & loosen (CCW) a leg [opp.] \\
Chair & Chair pull & pull a leg from its socket \\
Chair & Chair lift & lift the chair by its seat \\
\midrule
Drawer & Drawer pull & pull the drawer open \\
Drawer & Drawer push & push the drawer shut [opp.] \\
Drawer & Drawer lift & lift the drawer unit \\
\midrule
Cabinet & Cabinet attach & attach the left door to its hinge \\
Cabinet & Cabinet detach & detach the left door [opp.] \\
Cabinet & Cabinet lift & lift the cabinet by its body \\
\bottomrule
\end{tabularx}
\end{table}

\begin{table}[t]
\caption{Example message templates for desk screw. Each task has five templates. CoCoA is trained with all five.}
\label{tab:messages}
\centering
\scriptsize
\renewcommand{\arraystretch}{1.05}
\begin{tabularx}{\columnwidth}{@{}lX@{}}
\toprule
\# & Message \\
\midrule
1 & The desktop is upside down and flat on the table; I will clamp the upright threaded leg from above and screw it clockwise about world Z, viewed from above, into the underside socket. \\
2 & I will grasp the upper end of the vertical threaded desk leg with a top-down gripper and rotate it clockwise around world Z into the inverted desktop. \\
5 & I intend to fasten the vertical leg into the underside of the horizontal desktop by rotating only the leg clockwise around world Z. \\
\bottomrule
\end{tabularx}
\end{table}

All data collection, training, and closed-loop evaluation run in Isaac Sim via IsaacLab. A Franka Emika Panda arm performs the acting manipulation, and the support is a separately spawned Franka Hand placed directly at the selected contact and approach direction. This replaces full support-arm motion planning and isolates the choice of contact from arm kinematics and trajectory execution. Training data is capped at 256 accepted episodes per task for uniformity, matching the smallest task pool, and the split is frozen by episode before model selection and sampled with task balancing. Testing uses new closed-loop episodes in simulation rather than recorded episodes. We use two evaluations: the support-outcome evaluation scores executed support actions with task-specific success criteria, and the history-use evaluation measures how many executed failures precede success in separately collected retry sequences.

\subsection{Baselines}
\label{sec:baselines}

We compare CoCoA with four baselines on the full benchmark. All output the same kind of support action, a contact point and an approach direction, and are executed and scored in the same way. (i) A geometry-only baseline in the DualAfford lineage~\cite{DualAfford2022} predicts the support contact from geometry, conditioned on the acting arm's primary contact point $cp_1$, without language or retry context. It is blind to intent but not to geometry: $cp_1$ is often task-diagnostic (e.g.\ a screw head implies rotation, a rim implies translation), so this baseline can do well where the right support follows from where the acting arm grips. (ii) A structured-language baseline inspired by AffordBot's location-and-motion schema~\cite{AffordBot2025} concatenates CLIP-projected structured language features (operation family, motion type, signed motion axis) with geometry, without a shared embedding space, contrastive alignment, or retry context. It tests whether parsing the message into such features suffices without predicting each candidate's physical outcome. The remaining methods are (iii) the original A3D~\cite{A3D2026}, (iv) A3D with a raw frozen CLIP embedding appended, and (v) CoCoA. Each ablation retrains CoCoA with one component removed: the partner message (no language), the retry context (no previous attempts), or the comparator between intent and predicted outcome (no outcome compatibility).

\subsection{Evaluation Metrics}
\label{sec:metrics}

The primary reported metric is support success, the fraction of executed support actions that pass the task-specific success test of Section~\ref{sec:problem}. Each support-outcome and desk-subset task cell uses 20 single-attempt episodes, so one success changes a cell by five percentage points and small per-task differences should not be over-interpreted. Family and overall values aggregate their constituent task episodes.

\subsection{Does Partner Intent Improve Support?}
\label{sec:exp-main}

Table~\ref{tab:main-results} compares CoCoA with the baselines and component ablations. Two baselines receive no partner message: DualAfford-adapted and A3D choose the support from geometry alone. The other two receive the message, AffordBot-style as structured language features and A3D + raw CLIP as a raw CLIP embedding. Among the ablations, only the no-language variant receives no message. The primary comparison tests whether grounding partner intent in predicted outcomes improves support success over geometry-only adaptation and direct language concatenation.

\begin{table}[t]
\caption{Support success (\%): CoCoA against baselines and component ablations, under partner-intent messages. Each task cell uses 20 single-attempt episodes, and the overall value averages all 14 tasks. Higher is better, and \textbf{bold} marks the best value per column.}
\label{tab:main-results}
\centering
\scriptsize
\setlength{\tabcolsep}{2.0pt}
\begin{tabular}{@{}lccccc@{}}
\toprule
Method & Desk & Chair & Drawer & Cabinet & Overall \\
\midrule
DualAfford-adapted (geometry only) & \textbf{63.8} & 21.3 & 30.0 & 46.7 & 40.7 \\
AffordBot-style decomposition & 16.3 & 18.8 & 11.7 & 35.0 & 20.0 \\
A3D & 40.0 & 12.5 & 36.7 & 61.7 & 36.1 \\
A3D + raw CLIP & 42.5 & 20.0 & 25.0 & 63.3 & 36.8 \\
\textbf{CoCoA} & 38.8 & \textbf{56.3} & 60.0 & \textbf{93.3} & \textbf{60.0} \\
\midrule
No language & 36.3 & 43.8 & \textbf{73.3} & 48.3 & 48.9 \\
No previous attempts & 52.5 & 35.0 & 30.0 & 65.0 & 45.4 \\
No outcome compatibility & 26.3 & 28.8 & 46.7 & 6.7 & 27.1 \\
\bottomrule
\end{tabular}
\end{table}

\begin{table}[t]
\caption{Per-task support success (\%) underlying Table~\ref{tab:main-results}'s family and overall averages.}
\label{tab:per-task}
\centering
\scriptsize
\setlength{\tabcolsep}{2.6pt}
\begin{tabular}{@{}lccccc@{}}
\toprule
Task & DualAfford & AffordBot & A3D & A3D+CLIP & \textbf{CoCoA} \\
\midrule
Desk screw & \textbf{100.0} & 5.0 & 35.0 & 45.0 & 5.0 \\
Desk unscrew & 55.0 & 20.0 & \textbf{75.0} & 20.0 & 25.0 \\
Desk pull & \textbf{100.0} & 40.0 & 10.0 & 70.0 & 40.0 \\
Desk lift & 0.0 & 0.0 & 40.0 & 35.0 & \textbf{85.0} \\
Chair screw & 70.0 & 0.0 & 25.0 & 40.0 & \textbf{100.0} \\
Chair unscrew & 15.0 & 0.0 & 5.0 & \textbf{25.0} & 0.0 \\
Chair pull & 0.0 & \textbf{75.0} & 20.0 & 15.0 & 65.0 \\
Chair lift & 0.0 & 0.0 & 0.0 & 0.0 & \textbf{60.0} \\
Drawer pull & 75.0 & 0.0 & \textbf{80.0} & 60.0 & 50.0 \\
Drawer push & 15.0 & \textbf{35.0} & 30.0 & 15.0 & 30.0 \\
Drawer lift & 0.0 & 0.0 & 0.0 & 0.0 & \textbf{100.0} \\
Cabinet attach & 40.0 & 0.0 & 45.0 & 10.0 & \textbf{100.0} \\
Cabinet detach & \textbf{100.0} & 95.0 & \textbf{100.0} & 95.0 & 95.0 \\
Cabinet lift & 0.0 & 10.0 & 40.0 & \textbf{85.0} & \textbf{85.0} \\
\bottomrule
\end{tabular}
\end{table}

Among the complete-model rows, CoCoA has the highest family-average success on chairs, drawers, and cabinets and the highest overall value, while DualAfford-adapted is strongest on desks. The improvement is not uniform across tasks: CoCoA performs particularly well on the lift tasks and on cabinet attach, while geometry-based baselines remain clearly stronger on some tasks, such as desk screw and desk pull. We interpret per-task cells in which another method exceeds CoCoA as possible specialization on a support action that works especially well for that task. Geometry-only methods cannot distinguish opposite intents. They can still succeed on several tasks of the same object when a single support point stabilizes all of them, as the desk case below shows for DualAfford-adapted.

The per-task results (Table~\ref{tab:per-task}) show four notable cases. All methods perform poorly on chair unscrew: the support hand may not be spawned too close to the acting gripper, and the chair's parts are small for a Franka hand, so few convenient contact points remain. Chair lift has the same restriction, yet CoCoA is the only method that finds a working lift point. On the desk, DualAfford-adapted selects the same support point and direction for all four tasks (Figure~\ref{fig:candidate-qualitative}). Because the palm also holds the desktop, not only the gripper tips, this single support succeeds for screwing in, unscrewing, and pulling (100\%, 55\%, and 100\%). It thus found one point and direction that successfully supports different manipulations. It fails only for lifting (0\%), where the support must grip and raise the desk. CoCoA performs worst on the desk, especially on screwing in and unscrewing (5\% and 25\%). Two factors likely contribute. Methods that condition on the top of the leg, where the twist is applied, do better on desk screw (DualAfford-adapted, A3D, and A3D + CLIP, 35\% to 100\%). In addition, turning the leg gives the desktop a large angular momentum, so it spins easily and most desk training examples succeed only after earlier failures. These examples come with a retry history, which in CoCoA also adjusts the intent used for proposal and ranking (Section~\ref{sec:intent}). In the single-attempt evaluation this history is empty, so the intent differs from the one that accompanied most successful desk supports in training. Consistent with this, CoCoA trained without previous attempts reaches 52.5\% on desks instead of 38.8\%. Both explanations remain hypotheses. Finally, CoCoA is the only method that correctly distinguishes attaching the cabinet door from detaching it: all methods succeed on detach, but only CoCoA also succeeds on attach.

The ablations show where CoCoA's gains come from. Most remarkable is the variant trained without previous attempts. Every episode here allows a single attempt, so neither model sees a retry context at test time, and both receive the same inputs. Yet training without previous attempts lowers overall success from 60.0\% to 45.4\%. During training, CoCoA aligns the partner's message with the observed effects of earlier attempts in one shared space. This suggests that training with previous attempts improves the learned intent representation even without retry context at inference, possibly because aligning language with observed physical effects provides additional supervision for the first decision. This is consistent with the small gain from simply appending a CLIP embedding to A3D (36.8\%). Removing the outcome comparator causes the largest drop, to 27.1\%, because candidates are no longer ranked by whether their predicted motion fits the stated intent. The AffordBot-style baseline, which parses the message into structured features but predicts no outcomes, is similarly weak (20.0\%). Removing the message lowers success to 48.9\%, since predicted outcomes can then no longer be compared with what the partner will do.

\subsection{Does Partner Intent Causally Change Behavior?}
\label{sec:causal}

The main comparison shows how well each method supports, but not whether CoCoA actually uses the partner's message, since a policy can score well from geometry alone, for example with a support that happens to work for both intents of a pair. The question here is therefore causal: if only the message changes, does CoCoA select a different support action, and does that change matter for success? If the message is used, the opposite intent should move the selected contact or direction, and the support chosen for the wrong intent should be less successful on the true task.

To answer this, we hold the object state and random seed fixed and intervene only on the message. Conditions are: correct intent, opposite intent, no language, and a semantically related but physically incorrect message. The paired tasks are tighten/loosen, pull/push, and attach/detach. Lift tasks have no opposite intent. On drawer lift and cabinet lift, which serve as control tasks, the changed message therefore names a related action on the same object, such as pulling the drawer open or detaching the door. We report the change of contact and approach direction together with support success (Table~\ref{tab:causal-language}), alongside success under the correct-intent reference, which separates changes in the selected action from changes in task outcome and shows a possible floor effect in the reference.

Table~\ref{tab:causal-language} compares changes in the selected support action with reference and intervened success rates over paired episodes. These measurements distinguish sensitivity to the message from a change in task performance.

\begin{table}[t]
\caption{Causal language intervention. Each row averages $n$ episode pairs that share object state and seed but differ in the message given to CoCoA (correct vs.\ changed). Both selected support actions are executed on the original, unchanged task. Contact shift and direction change compare the two actions, and success (\%) is given as correct $\rightarrow$ changed message.}
\label{tab:causal-language}
\centering
\scriptsize
\setlength{\tabcolsep}{2.0pt}
\begin{tabular}{@{}llcccc@{}}
\toprule
Task group & Message & $n$ & \shortstack{Contact\\shift (m)} & \shortstack{Direction\\change ($^\circ$)} & Success \\
\midrule
Opposite-intent & Opposite intent & 117 & 0.159 & 61.93 & 50.4 $\rightarrow$ 41.0 \\
pairs (6 tasks) & No language & 98 & 0.136 & 49.45 & 56.1 $\rightarrow$ 40.8 \\
\midrule
Control tasks & Related, wrong action & 40 & 0.144 & 1.22 & 50.0 $\rightarrow$ 0.0 \\
(2 tasks) & No language & 38 & 0.174 & 0.51 & 52.6 $\rightarrow$ 0.0 \\
\bottomrule
\end{tabular}
\end{table}

Changing only the message changes CoCoA's support action. For the opposite-intent pairs, the opposite message moves the selected contact by 16\,cm on average and turns the approach direction by about $62^\circ$, and removing the message has a similar effect. CoCoA thus does not select one support regardless of intent. These changes also affect success: on average, the support selected for the opposite intent, or without a message, succeeds less often on the true task (50.4\% $\rightarrow$ 41.0\% and 56.1\% $\rightarrow$ 40.8\%). On the control tasks, the related but wrong message moves the contact by a similar distance and drops success to zero, while the direction barely changes because lift tasks always use a vertical approach. Together, these results indicate that CoCoA's selected support actions are sensitive to the communicated intent, and that this sensitivity can affect physical task success.

\begin{figure}[t]
  \centering
  \includegraphics[width=\columnwidth]{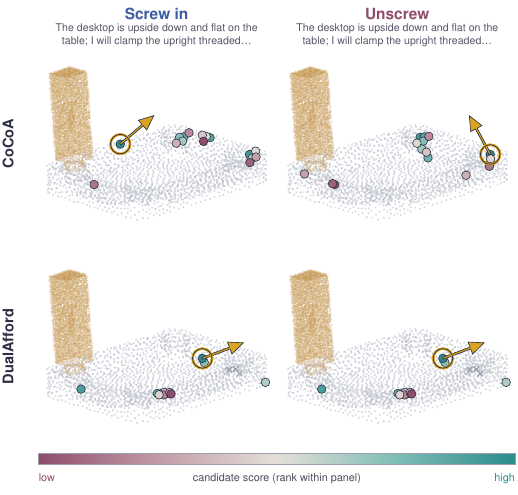}
  \caption{Support candidates for opposite partner intents on identical desk geometry. Dots are candidate contacts, colored by their score rank within each panel, and grey crosses are contacts without a feasible approach direction. The ring and arrow mark the selected contact and approach direction. CoCoA (top) moves its selected contact by 22.4\,cm when the message changes from screwing in to unscrewing the leg. DualAfford-adapted (bottom), which receives no message, selects the same support action in both cases.}
  \label{fig:candidate-qualitative}
  \Description{Four point-cloud renders of the same desk in two rows and two columns. Columns: the screw-in message and the unscrew message. Rows: CoCoA and DualAfford-adapted. Candidate contacts are colored from low to high score, and an arrow marks the selected contact and approach direction. For CoCoA the selected contact differs between the two messages, while for DualAfford-adapted it is the same.}
\end{figure}

Figure~\ref{fig:candidate-qualitative} shows one paired-intent example for CoCoA and DualAfford-adapted.

\subsection{CoCoA Retry Behavior}
\label{sec:retry-context}

The single-attempt evaluation never uses the retry context, because the history is empty before a first attempt. To see how CoCoA uses earlier attempts, we let it retry after a failure, with up to nine attempts (eight retries), matching the encoder's eight-attempt horizon. Across 82 successful episodes, success follows 0.30 failed attempts on average: 0.50 on desks (24 episodes), 0.04 on chairs (24), 0.44 on drawers (18), and 0.25 on cabinets (16). The amount of retry context used before success thus varies across object families.
Desks need the most retries and are also where CoCoA's single attempts succeed least often (Table~\ref{tab:main-results}), so there the context of earlier attempts lets CoCoA complete the support after a failed first attempt.
\subsection{Language Representation Comparison}
\label{sec:exp-language}

To test whether the results depend on the choice of text encoder, we compare structured grounding built on three frozen text encoders: CLIP~\cite{CLIP2021}, the Sentence-Transformers \texttt{all-MiniLM-L6-v2} checkpoint~\cite{Reimers2019SentenceBERT,AllMiniLML6v2}, and BERT-base~\cite{Devlin2019BERT}. They respectively use image--text contrastive training, sentence-pair contrastive fine-tuning, and masked-language modeling, which separates backbone choice from the effect of structured intent heads under matched geometry and retry context.

Table~\ref{tab:language-representation} reports per-object and overall support success for each frozen text backbone.

\begin{table}[t]
\caption{Language representation comparison (support success \%): structured rows differ only in the frozen text backbone. Structured CLIP is CoCoA's row from Table~\ref{tab:main-results}.}
\label{tab:language-representation}
\centering
\footnotesize
\setlength{\tabcolsep}{3.2pt}
\begin{tabular}{@{}lccccc@{}}
\toprule
Representation & Desk & Chair & Drawer & Cabinet & Overall \\
\midrule
\textbf{Structured CLIP (CoCoA)} & 38.8 & 56.3 & 60.0 & \textbf{93.3} & \textbf{60.0} \\
Structured Sentence-BERT & 41.3 & 57.5 & \textbf{61.7} & 63.3 & 55.0 \\
Structured BERT-base & \textbf{48.8} & \textbf{66.3} & 26.7 & 36.7 & 46.4 \\
\bottomrule
\end{tabular}
\end{table}

CLIP reaches the highest overall support success (60.0), ahead of Sentence-BERT (55.0). The two are close on desks, chairs, and drawers and differ mainly on cabinets. BERT-base leads on desks and chairs but trails substantially on drawers and cabinets, for a lower overall value (46.4). Outside cabinets, the two contrastively trained backbones perform similarly despite different pretraining objectives, which is consistent with the structured intent heads carrying most of the task-relevant signal and the frozen backbone being a secondary factor.

\subsection{Desk-Subset Comparison with a Fine-Tuned VLA}
\label{sec:exp-vla}

Vision-language-action (VLA) models offer a different route to language-conditioned support: they map camera images and an instruction directly to joint actions. To test whether such a model can learn the support role, we fine-tune $\pi_{0.5}$ on demonstrations of the four desk tasks, recollected in DROID format~\cite{DROID2024} with two RGB views, measured joint and gripper state, and executed 8-D support-arm actions, 200 rollouts in total and 50 per task. The official $\pi_{0.5}$ DROID checkpoint~\cite{pi05} is LoRA-fine-tuned~\cite{LoRA2022} by joint replay for 30,000 steps to predict 15-step joint-action chunks, which the support Franka executes directly. Since it outputs joint actions instead of a contact and direction, and its data cover only the desk family, we report it separately from the 14-task comparison.

\begin{table}[t]
\caption{Desk-subset comparison with $\pi_{0.5}$ (completion \%, $n{=}20$). Both methods are trained on the desk tasks only.}
\label{tab:desk-subset}
\centering
\footnotesize
\setlength{\tabcolsep}{3.2pt}
\begin{tabular}{@{}lccccc@{}}
\toprule
Method & Screw & Unscrew & Pull & Lift & Overall \\
\midrule
$\pi_{0.5}$ (joint replay) & 0.0 & 0.0 & 0.0 & 0.0 & 0.0 \\
\textbf{CoCoA (desk-only)} & \textbf{35.0} & \textbf{75.0} & \textbf{15.0} & \textbf{45.0} & \textbf{42.5} \\
\bottomrule
\end{tabular}
\end{table}

In Table~\ref{tab:desk-subset}, $\pi_{0.5}$ does not complete any of the four desk tasks, while desk-only CoCoA reaches 42.5\% overall. Part of this gap likely reflects the amount of supervision, 200 joint-space demonstrations, as much as the architecture. We therefore read it as evidence that CoCoA's action abstraction is learnable from limited demonstrations, not as a general claim that $\pi_{0.5}$ cannot perform support behaviors.

\subsection{Hardware Demonstration}
\label{sec:hardware}

\begin{figure}[t]
  \centering
  \includegraphics[width=0.8\columnwidth]{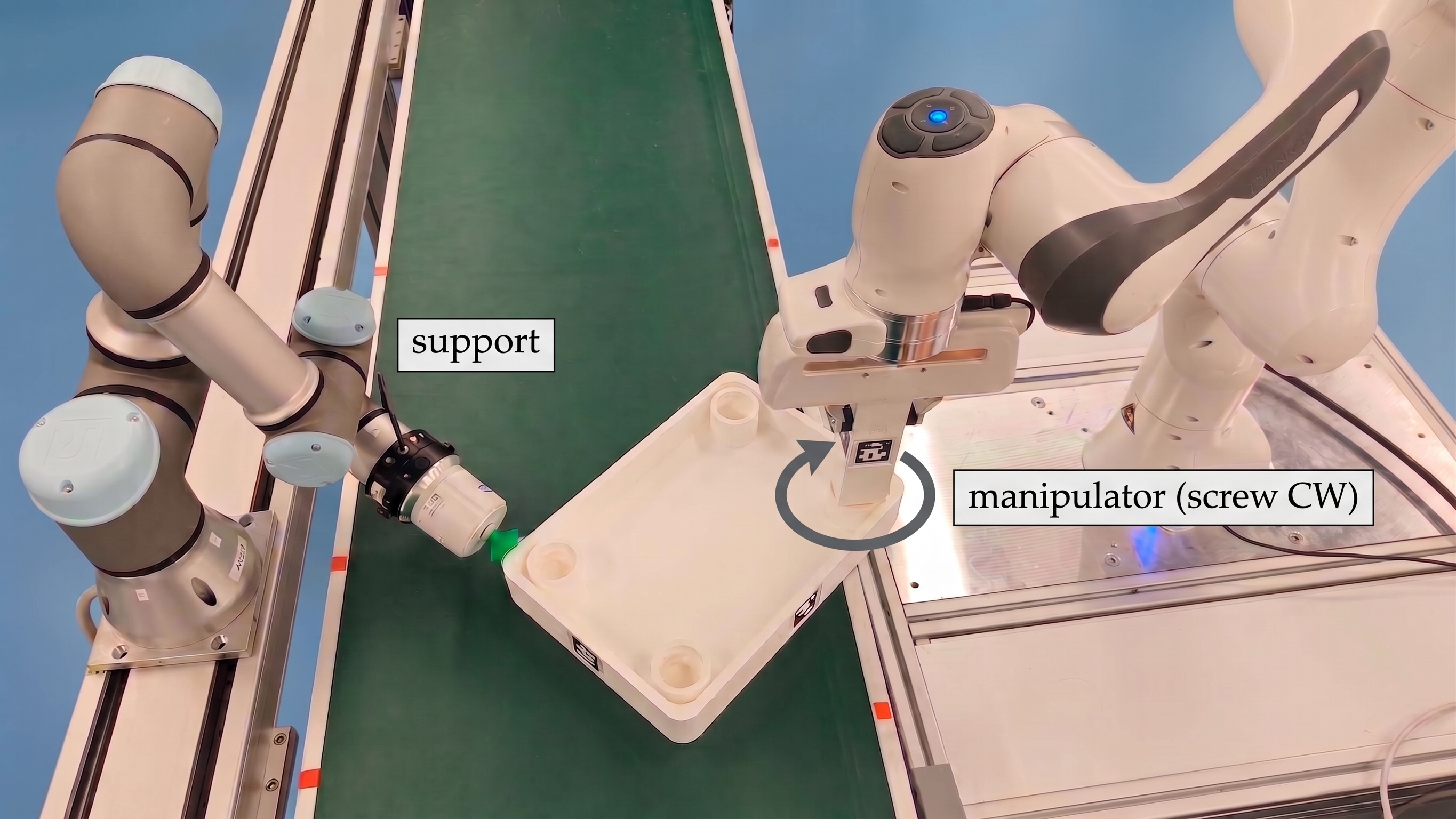}
  \caption{Real-world demonstration of desk screw: a UR3 arm (\emph{support}) holds the desktop while a separate \emph{manipulator} screws in the leg clockwise.}
  \label{fig:hardware}
  \Description{Photo of the real-world setup: a UR3 arm labeled support holds a desktop while a second manipulator arm screws a leg in clockwise.}
\end{figure}

Because CoCoA specifies a contact and approach direction rather than joint commands, a robot-specific controller can realize its output on a different embodiment. In Figure~\ref{fig:hardware}, a real UR3 supports the desk while a separate manipulator executes the communicated clockwise transformation.

\section{Limitations}
\label{sec:limitations}

CoCoA predicts an abstract contact and approach direction rather than force, compliance, or a full trajectory, so execution depends on the receiving robot's controller and calibration. In simulation, the support gripper is placed directly at the selected pose rather than moved there by a full support arm. Retry tokens are pooled without positional encoding, so apart from the coarse category of the latest movement, the model cannot represent their order. The structured intent heads encourage physically meaningful distinctions but do not guarantee compositional or open-world language understanding, and the benchmark covers only four object families.

The critic is supervised only on executed terminal actions but ranks generated candidates at inference, which creates a distribution shift. The direction generator also has limited sample diversity, so CoCoA supplements its nominal prediction with a fixed sweep of feasible directions, which preserves feasible coverage but limits candidates to a hand-designed set. We also do not report a separate error analysis of the predicted displacement ${\Delta o}$.

Finally, the hardware demonstration is a qualitative example of a real robot executing CoCoA's support action and does not establish the reliability or generality of sim-to-real transfer. 

\section{Conclusion}

We introduced CoCoA, a formulation and model for communicating a partner's intended object transformation to a support robot, which grounds partner intent in predicted candidate outcomes. On our benchmark, CoCoA obtains the strongest overall success (60.0\%), far above A3D with a raw CLIP embedding (36.8\%). The ablations indicate that this gain comes from aligning the message with the observed effects of earlier attempts and with predicted outcomes in one shared space, since removing previous attempts or the outcome comparator lowers success to 45.4\% and 27.1\%. Paired interventions show that changing the message changes the selected contact, approach direction, and support success. A real-world UR3 demonstration illustrates the embodiment-independent execution interface. These results demonstrate the potential of partner-intent communication for selecting complementary physical support actions, and provide a foundation for further study of ad hoc cooperation between heterogeneous robots.

\section*{Use of AI Assistants}

We used AI assistants in this work: Claude Code (Anthropic) with Claude Opus 5.5 and Claude Sonnet 5, and the Codex CLI (OpenAI) with GPT-5.6. They wrote and debugged code for data collection, training, and evaluation, ran and monitored experiments, and helped edit this manuscript. The authors checked all references against their sources and take full responsibility for this paper.

\bibliographystyle{ACM-Reference-Format}
\bibliography{cocoa_icra,aamas_extra}

\end{document}

%% file: fig_architecture.tex
\begingroup%
\sansmath%
\definecolor{cLang}{HTML}{3B5BA5}%
\definecolor{cMem}{HTML}{B9822F}%
\definecolor{cGeo}{HTML}{2F8F6B}%
\definecolor{cOut}{HTML}{2C8C8C}%
\definecolor{cShare}{HTML}{D9A521}%
\definecolor{cHead}{HTML}{8E4E6B}%
\definecolor{cInk}{HTML}{2B2D42}%
\newdimen\archunit%
\archunit=\dimexpr\linewidth/180\relax%
\newcommand{\archbodyfont}{\fontfamily{phv}\fontseries{m}\fontsize{7.1}{8.4}\selectfont}%
\newcommand{\archheadfont}{\fontfamily{phv}\fontseries{b}\fontsize{8}{9.2}\selectfont}%
\newcommand{\archtagfont}{\fontfamily{phv}\fontseries{b}\fontsize{7}{8.2}\selectfont}%
\newcommand{\archsectionfont}{\fontfamily{phv}\fontseries{b}\fontsize{8.6}{10.2}\selectfont}%
\newcommand{\archmodule}[8]{%
  \node[module=#2, minimum width=#5\archunit, minimum height=#6mm,
    text width=\dimexpr#5\archunit-10pt\relax] (#1) at (#3,#4) {%
      {\archheadfont\strut\mbox{#7}}\\[-0.6pt]%
      {\archbodyfont\strut\mbox{#8}}};
}%
\begin{tikzpicture}[
  x=\archunit, y=1mm, text=cInk,
  lane/.style={rounded corners=4pt, fill=#1!5, draw=#1!22,
    line width=0.45pt},
  lanetag/.style={font=\archtagfont, text=#1!75!black, rotate=90,
    inner sep=0pt, outer sep=0pt},
  module/.style={draw=#1!78!black, fill=#1!6, rounded corners=2.5pt,
    line width=0.65pt, align=center, inner xsep=5pt, inner ysep=3pt,
    outer sep=0pt},
  contextpanel/.style={draw=cShare!85!black, fill=cShare!7,
    densely dashed, rounded corners=4pt, line width=0.8pt},
  flow/.style={-{Stealth[length=4.2pt,width=3.6pt]}, draw=cInk!72,
    line width=0.75pt, rounded corners=2pt},
  condition/.style={-{Stealth[length=4.2pt,width=3.6pt]}, densely dashed,
    line width=0.8pt, rounded corners=3pt,
    preaction={draw=white, solid, line width=2.6pt, arrows=-}},
  feedback/.style={-{Stealth[length=4.2pt,width=3.6pt]},
    draw=cMem!82!black, line width=0.8pt, rounded corners=3pt,
    preaction={draw=white, line width=2.5pt, arrows=-}},
  arrowlabel/.style={font=\archbodyfont, fill=white, inner xsep=2.5pt,
    inner ysep=1pt, text=cInk!78},
  legendlabel/.style={font=\archbodyfont, anchor=west, inner sep=0pt,
    outer sep=0pt, text=cInk!82},
]
  \path[use as bounding box] (0,14) rectangle (180,85);

  \begin{scope}[on background layer]
    \path[lane=cLang] (2,65.5) rectangle (90,80.5);
    \path[lane=cMem]  (2,48.5) rectangle (90,63.5);
    \path[lane=cGeo]  (2,31.5) rectangle (90,46.5);
  \end{scope}
  \node[lanetag=cLang] at (5.5,73) {LANGUAGE};
  \node[lanetag=cMem]  at (5.5,56) {HISTORY};
  \node[lanetag=cGeo]  at (5.5,39) {GEOMETRY};

  \archmodule{message}{cLang}{18}{73}{20}{10}{Message}{partner intent $l$}
  \archmodule{textenc}{cLang}{47.5}{73}{27}{10}{CLIP + heads}{structured intent}
  \archmodule{intent}{cLang}{78.5}{73}{21}{10}{Intent}{intent $z_l$}

  \archmodule{attempts}{cMem}{18}{56}{20}{10}{Attempts}{$a_i,\,m_i$ history}
  \archmodule{histenc}{cMem}{47.5}{56}{27}{10}{Attempt encoder}{measured movements}
  \archmodule{history}{cMem}{78.5}{56}{21}{10}{Retry pool}{$z_H,\,\bar z_H$}

  \archmodule{cloud}{cGeo}{18}{39}{20}{10}{Point cloud}{object shape $P$}
  \archmodule{pointnet}{cGeo}{47.5}{39}{27}{10}{PointNet++}{surface encoder}
  \archmodule{geometry}{cGeo}{78.5}{39}{21}{10}{Features}{geometry $f_n$}

  \draw[flow] (message) -- (textenc);
  \draw[flow] (textenc) -- (intent);
  \draw[flow] (attempts) -- (histenc);
  \draw[flow] (histenc) -- (history);
  \draw[condition, draw=cLang] (intent.south) -- (history.north);
  \draw[flow] (cloud) -- (pointnet);
  \draw[flow] (pointnet) -- (geometry);
  \node[contextpanel, minimum width=38\archunit, minimum height=32mm,
    inner sep=0pt, outer sep=0pt] (context) at (112,64.5) {};
  \node[anchor=base west, font=\archsectionfont, text=cInk,
    inner sep=0pt, outer sep=0pt] at (93,82)
    {Physical-effect context};
  \archmodule{fused}{cShare}{112}{73}{31}{10}{Fused context}{$z_l',\,z_H'$}
  \archmodule{prediction}{cOut}{112}{56}{31}{10}{Prediction context}{$z_l,\,\bar z_H$}
  \draw[flow, draw=cLang] (intent.east) -- (fused.west);
  \draw[flow, draw=cMem!88!black] (history.east) -- (prediction.west);
  \node[font=\archbodyfont, text=cInk!62, inner sep=0pt, outer sep=0pt]
    at (112,64.5) {shared inputs: language + retry};

  \node[anchor=base west, font=\archsectionfont, text=cInk,
    inner sep=0pt, outer sep=0pt] at (135.5,82) {Candidate evaluation};
  \archmodule{critic}{cHead}{155.5}{73}{40}{10}{3\enspace Score candidates}{critic score $s_j$}
  \archmodule{outcome}{cOut}{155.5}{56}{40}{10}{2\enspace Predict outcome}{$z_{o,j}\rightarrow{\Delta o}_j$}
  \archmodule{proposal}{cGeo}{155.5}{39}{40}{10}{1\enspace Propose candidates}{$a_j=(p_j,u_j)$}
  \archmodule{execute}{cInk}{155.5}{22}{40}{10}{4\enspace Execute support}{selected action $a^*$}
  \archmodule{observe}{cOut}{112}{22}{31}{10}{Observe effects}{movement $m_{h+1}$}
  \archmodule{update}{cMem}{78.5}{22}{27}{10}{Update history}{only when retrying}

  \draw[flow, draw=cGeo] (geometry.east) -- (proposal.west);
  \draw[condition, draw=cOut] (prediction.east) -- (outcome.west);
  \draw[flow] (proposal.north) -- (outcome.south);
  \draw[flow] (outcome.north) -- (critic.south);
  \draw[condition, draw=cShare!82!black]
    (fused.east) -- (133,73) -- (critic.west);
  \fill[cShare!82!black] (133,73) circle[radius=1pt];
  \draw[condition, draw=cShare!82!black] (133,73) -- (133,40.5)
    -- ([yshift=1.5mm]proposal.west);

  \draw[flow] (critic.east) -- (179,73) -- (179,22) -- (execute.east);
  \draw[flow, draw=cOut] (execute.west) -- (observe.east);
  \draw[flow, draw=cMem!82!black] (observe.west) -- (update.east);
  \draw[feedback] (update.west) -- (63.5,22) -- (63.5,47.5)
    -- (18,47.5) -- (attempts.south);

  \draw[flow] (4,25) -- (13,25);
  \node[legendlabel] at (15,25) {solid: pipeline / information flow};
  \draw[condition, draw=cShare!82!black] (4,19) -- (13,19);
  \node[legendlabel] at (15,19) {dashed: context conditioning};
\end{tikzpicture}%
\endgroup%